\documentclass[a4paper,fleqn]{cas-dc}

\usepackage[numbers]{natbib}
\usepackage{hyperref}
\usepackage{multirow}
\usepackage[ruled,vlined]{algorithm2e}
\usepackage{enumitem}

\def\tsc#1{\csdef{#1}{\textsc{\lowercase{#1}}\xspace}}
\tsc{WGM}
\tsc{QE}

\begin{document}
\let\WriteBookmarks\relax
\def\floatpagepagefraction{1}
\def\textpagefraction{.001}

\shorttitle{Generating Multi-level Equivalent Parallel Exam Papers}    


\title [mode = title]{Multi-level Equivalent Parallel Exam Papers Generation via Heterogeneous Graph-based Reinforcement Learning}  

\author[1]{Zhizezhang Gao}[orcid=0009-0003-8545-0376]
\ead{gaozhizezhang@stumail.nwu.edu.cn}
\cormark[2]
\credit{Conceptualization of this study, Methodology, Literature Review, Formal analysis, Software, Figure, Writing – original draft, Writing – review and editing}

\author[1]{Jiaqi Liu}[orcid=0009-0008-4718-5766]
\ead{202322935@stumail.nwu.edu.cn}
\cormark[2]
\credit{Conceptualization of this study, Methodology, Software, Figure,Writing – original draft, Writing – review and editing}

\author[1]{Kaixuan Li}[orcid=0009-0004-6101-6011]
\ead{202221516@stumail.nwu.edu.cn}
\cormark[2]
\credit{Conceptualization of this study, Investigation, Methodology, Literature Review, Software, Figure, Writing – original draft, Writing – review and editing}

\author[2]{Mohammed Saqr}
\ead{mohammed.saqr@uef.fi}
\credit{Writing - review and editing}

\author[1]{Xia Sun}[orcid=0000-0003-0572-641X]
\ead{raindy@nwu.edu.cn}
\credit{Conceptualization of this study, Methodology, Writing – review and editing}

\author[1]{Jun Feng}[orcid=0000-0002-0706-2103]
\cormark[1]
\ead{fengjun@nwu.edu.cn}
\credit{Conceptualization of this study, Methodology, Funding acquisition, Project administration, Writing – original draft, Writing – review and editing}

\affiliation[1]{organization={School of Computer Science, Northwest University}, 
	city={Xi'an},
	country={China}
}
\affiliation[2]{organization={University of Eastern Finland}, 
	city={Joensuu},
	country={Finland}
}

\cortext[cor1]{Corresponding author: fengjun@nwu.edu.cn}
\cortext[cor2]{These authors contribute equally to this work.}

\begin{abstract}
Parallel paper generation (PPG) aims to automatically produce multiple exam papers that are distinct in content yet equivalent in assessment quality, a task increasingly important in smart education. Existing methods largely rely on metaheuristic optimization or deep knowledge tracing, but they treat students, questions, and knowledge as isolated components and overlook rich inter- and intra-layer interactions. As a result, they struggle to guarantee multi-level equivalence across generated papers. To address this, we propose GRL-EPG, a heterogeneous graph-based reinforcement learning framework that unifies student-question-knowledge modeling and multi-objective exam paper generation (EPG). Specifically, we construct a heterogeneous graph using student-question interactions, question-knowledge mappings, and knowledge texts. A multi-layer graph attention network aggregates cross-layer information, and a reinforcement learning agent jointly optimizes four key objectives when generating exam papers: difficulty, validity, rationality, and discrimination. Building on this framework, we design a PPG algorithm that replaces questions via natural knowledge-linked subsets, enhancing structural parallelism across exam papers. With introduction of reliability, we propose other three new indicators: knowledge distribution entropy, knowledge frequency quotient, and connected components entropy, to provide a comprehensive evaluation framework which assesses equivalence across four levels: group, individual, knowledge, and problem. Extensive experiments on three real-world datasets demonstrate that GRL-EPG achieves state-of-the-art performance while maintaining strong multi-level equivalence. Analysis further reveals how the model balances trade-offs among potentially conflicting exam objectives. Our code and datasets are available at \url{https://github.com/Gzzz2022/GRL-EPG}.
\end{abstract}


\maketitle

\section{Introduction}\label{1}

Online learning systems provide rich resources and interactive feedback that support educators and improve students' learning experiences \citep{ahmed2024classification, felsinger2024video, lu2023interpreting}. However, scientifically sound evaluations remain necessary to verify mastery. Exam papers are a primary assessment tool and, when combined with analytics and personalized feedback, support precision teaching in intelligent educational environments \citep{tomasevic2020overview, khairy2024prediction, li2025level}.                                                                                                             

Manually creating high-quality exam papers is time-consuming and requires deep knowledge of curricula, question banks, and students' mastery, a burden that grows in large-scale online courses \citep{wu2020exam}.  \textbf{E}xam \textbf{p}aper \textbf{g}eneration (EPG) should also reflect students' learning progress and teachers' objectives. Building on EPG, the task of \textbf{p}arallel \textbf{p}aper \textbf{g}eneration (PPG) needs to design multiple different versions of exam papers which share almost identical assessment efficacy while containing nearly distinct sets of questions, ensuring fairness in assessment and mitigates risk of cheating. Thus, the demand for automated EPG and PPG that cater to personalized needs of teachers and students is increasingly growing \citep{nguyen2012large, bang2024pilot, li2024test}.

Prior EPG work has improved meta-heuristic methods to optimize attributes such as difficulty and discrimination under global sampling framework \citep{nguyen2021multiple, gan2025design}. Despite progress, such methods rely on expert-labeled question attributes and typically ignore student performance on assembled paper \citep{wu2020exam}.

Recent EPG approaches use deep knowledge tracing (DKT) to model student learning and guide paper generation, often outperforming classical meta-heuristics \citep{wu2020exam, wu2022examgan, shang2023reinforcement}. However, DKT-based methods usually treat student-question and question-knowledge relations as separate stages, underutilizing prior knowledge graphs and cross-layer interactions, and they also commonly rely on manually partitioned question subsets to reduce search space \citep{shang2023reinforcement}.

Subsequently, with the advancement of research, the closely related task of parallel paper generation (PPG) has attracted attention. Previous studies have primarily employed EPG algorithms to generate multiple papers and evaluated their effectiveness based on overall population-level metrics \citep{wu2022examgan, shang2023reinforcement}. Nevertheless, this approach mainly focuses on the equivalence of assessment across student groups, while \textbf{{ overlooking three other critical levels of equivalence: individual students, knowledge, and problem}}.

\begin{figure}[pos=t]
	\includegraphics[width=\linewidth]{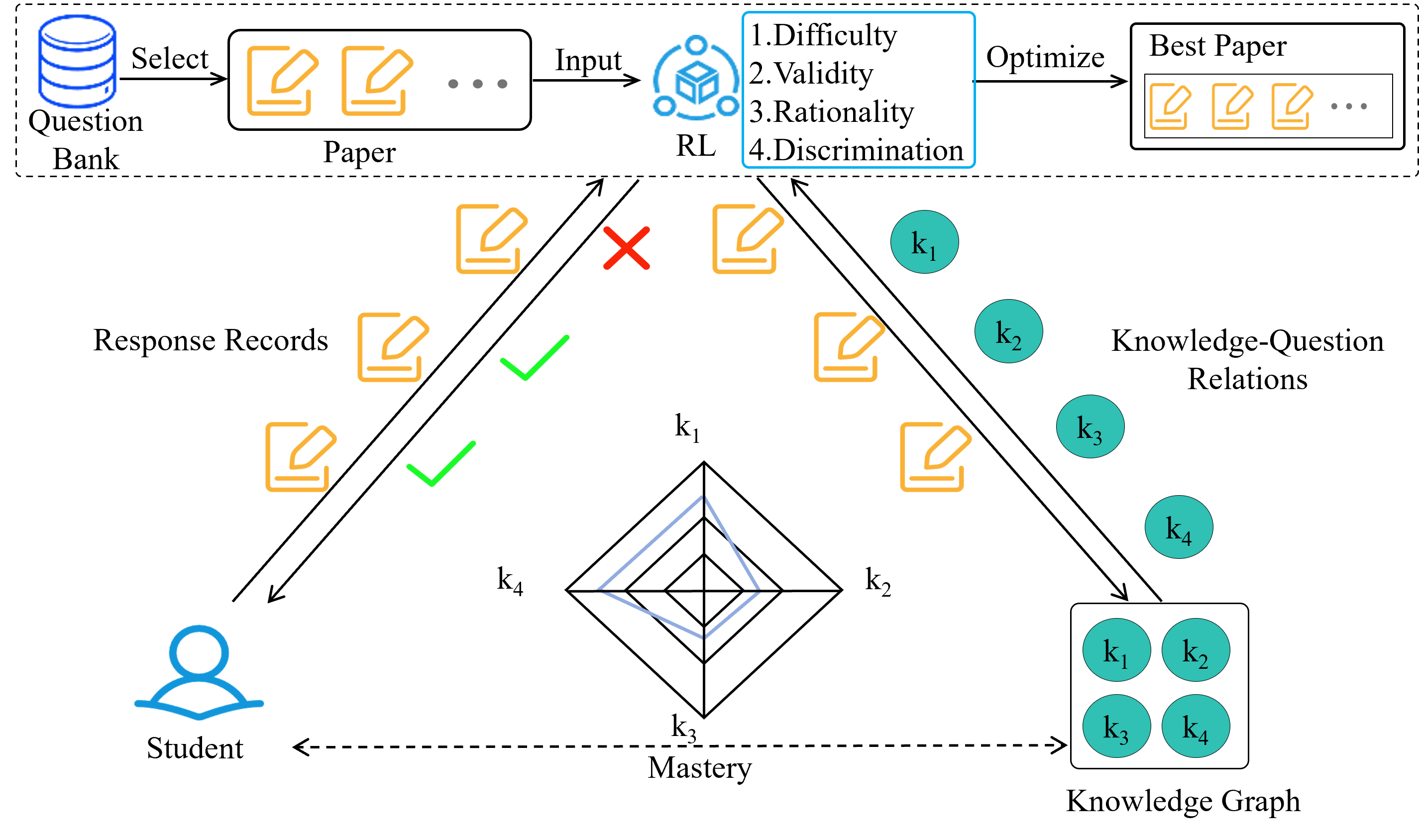}
	\centering
	\caption{Illustration of our GRL-EPG framework: comprehensive structure of students-questions-knowledge heterogeneous graph-based reinforcement learning.}
	\label{framework}
\end{figure}

To address these gaps, we propose GRL-EPG as shown in Fig. \ref{framework}, a heterogeneous graph-based reinforcement learning framework that jointly models students, questions, and knowledge and optimizes multiple paper-level objectives. First, we construct the student-question-knowledge heterogeneous graph by incorporating students' response records, knowledge-question relations, and textual knowledge based on graph cognitive diagnosis. Then, we design a multi-objective reinforcement learning (RL) agent to harmonize difficulty, validity, rationality, and discrimination. Specifically, difficulty corresponds to test-level difficulty and test targeting in Classical Test Theory (CTT) and Item Response Theory (IRT) \citep{lord2008statistical}; discrimination reflects the ability of a test to differentiate examinees with different proficiency levels, which is a core concept in both CTT and IRT. The validity objective operationalizes content validity by aligning the knowledge distribution of generated papers with the intended curriculum coverage, as emphasized in classical assessment standards \citep{kubiszyn2024educational}. Finally, rationality captures score distribution targeting, which is closely related to the notion of test information concentration around a target ability level in IRT. Framing these objectives in this way clarifies how the proposed technology serves fundamental assessment principles rather than purely technical optimization goals. Based on this framework, we design a PPG algorithm that uses natural sub-question sets (questions linked to knowledge nodes) to replace items while preserving parallel correlations. Our study aims to investigates following research questions:
\begin{itemize}
	\item {{\bfseries RQ1:}} How does GRL-EPG perform in EPG compared with SOTA methods?
	\item {{\bfseries RQ2:}} How does each objective within GRL-EPG contributes to the EPG task?
	\item {{\bfseries RQ3:}} Can GRL-EPG produce parallel papers that maintain equivalence across multiple levels?
\end{itemize}

And our contributions are concluded as follows:

\begin{itemize}
	\item A novel heterogeneous graph-based reinforcement learning framework GRL-EPG is designed to model student-question-knowledge holistically and jointly optimizes four paper objectives: difficulty, validity, rationality, and discrimination.
	
	\item We propose a novel PPG algorithm, where the questions connected to knowledge nodes and their adjacent nodes in the graph are treated as natural sub-question sets, enabling equivalent question replacement to create parallel exam papers while maintaining consistent assessment efficacy across different versions.
	
	\item Based on the definition of parallel papers, with the introduction of reliability, we propose three novel indicators: knowledge distribution entropy, knowledge frequency quotient, and connected components entropy, to construct a comprehensive evaluation framework that assesses equivalence across four hierarchical levels: student group, individual, knowledge, and question.
\end{itemize}

The rest of this paper is organized as follows. Related work is reviewed in Section \ref{2}. The problem definitions of EPG and PPG are described in Section \ref{3}. Then, we detail the methodology of our GRL-EPG framework in Section \ref{4}, including the construction and iterations of student-question-knowledge heterogeneous graph, exam paper update based on graph and four objectives guided reinforcement learning, and knowledge node-based parallel paper generation algorithm. Section \ref{5} presents experimental setup, results, visualizations, and in-depth analysis in detail. Finally, Section \ref{6} is conclusions.

\section{Related Work}\label{2}
\subsection{Exam Paper Generation}\label{2.1}
Researchers have explored various EPG algorithms, which can be categorized into three types: random generation, meta-heuristic algorithms, and recent deep learning-based methods. The first type focuses on randomly selecting questions from a question bank, including random selection \citep{chim2019automatic}, random sequencing \citep{ nguyen2021multiple}, and shuffling algorithms \citep{abd2019automated}. While simple and easy to implement and deploy, these methods lack control over exam specifications, such as difficulty. 

The second type treats exam generation as an optimization problem, using meta-heuristic algorithms to optimize multi-objective paper construction \citep{gan2025design}. This includes local search algorithms like simulated annealing \citep{yang2015design}, hybridization algorithms like mathematical programming \citep{nguyen2012large}, swarm-based algorithms like particle swarm optimization \citep{nguyen2019multi}, and evolutionary-based algorithms like genetic algorithms \citep{gan2025design}. Extensive research into improving these algorithms, which often suffer from low search efficiency in later stages leading to local optima, has significantly advanced the progress of EPG over the past decade \citep{nguyen2021multiple}. However, these methods heavily rely on expert-labeled specifications such as difficulty, knowledge coverage, and duration \citep{shang2023reinforcement}. In fact, these specifications are inherently relative measures, as students at different stages of learning may perceive them differently. Expert labeling is not only prone to bias but also inefficient.

To address above issues, the third type splits the task into two stages: the first stage introduces DKT to assess students' knowledge mastery based on their response records, while the second stage optimizes the generated paper according to students' predicted performance via different generation strategies: GA, dynamic programming \citep{wu2020exam}, \textbf{g}enerative \textbf{a}dversarial \textbf{n}etworks (GAN) \citep{wu2022examgan}, and reinforcement learning \citep{shang2023reinforcement}. These methods replace traditional expert-labeled specifications with neural network-predicted values. Ideally, the quality of an exam paper should be validated by its outcomes-specifically, students' actual performance. However, in practice, exams cannot be administered to students prior to their official release due to confidentiality concerns, which are intended to prevent leaks and cheating \citep{wu2020exam}. Therefore, simulating students' current learning progress and knowledge mastery to predict their performance on generated papers serves as an ideal alternative, enabling the incorporation of other exam specifications related to student performance as optimization indicators for paper generation, such as the ideal discrimination and distribution of the exam paper for teachers \citep{wu2022examgan}. 

\subsection{Parallel Paper Generation}\label{2.2}
A task closely related to EPG is proposed: parallel paper generation (PPG), which involves creating multiple papers with equivalent assessment effectiveness \citep{wu2022examgan, shang2023reinforcement}. This is typically applied in large-scale exams to prevent cheating and ensure fairness. Nevertheless, to the best of our knowledge, there are only two works consider this task. Wu et al. \citep{wu2022examgan} designed Twin-ExamGAN, which consists of two GAN generator, to generate a pair of parallel papers. Shang et al. \citep{shang2023reinforcement} used their MOEPG method to directly generate multi similar optimal exam papers. Thus, deep learning-based study in EPG and PPG is still in the early stage, and existing methods only partially model three-layer structure of student-question-knowledge, failing to fully leverage the rich inter-layer interactions and intra-layer structural information, and depend on manually dividing question subsets to enhance efficiency \citep{shang2023reinforcement}. Additionally, they only consider overall equivalence of parallel papers for entire student group, which does not necessarily imply equivalence at the individual student, knowledge, or question level. These are motivations of our study.

\subsection{Student Performance Prediction}\label{2.3}
Predicting student performance on generated exam paper has become a key prerequisite for EPG tasks. Extensive research has explored performance prediction from two perspectives: knowledge tracing and cognitive diagnosis \citep{shen2024survey, li2025novel}. While the former focuses on tracking changes in students' knowledge states, the latter emphasizes diagnosing learning outcomes at a given stage \citep{sun2023wse, xu2024modeling, pradeesh2026outcome}. Both approaches previously have relied on analyzing learning sequences \citep{sun2025daskt}. Recently, researchers have increasingly recognized that graph-based methods, which integrate student-question-knowledge triad into a unified framework \citep{gao2021rcd}, can extract richer internal features, capture deeper inter-layer interactions and intra-layer structural relations, and uncover the flow and transfer of information between entities, thereby offering more accurate representation of student ability and performance prediction \citep{gao2021rcd}. Then, it turns out that by linking knowledge across different parts within a subject, question banks, students' learning records, and individual capabilities, knowledge graphs effectively organize and integrate large-scale educational resources and students information \citep{chen2020review, zhu2023stable}. This provides a solid foundation for downstream tasks like student performance prediction. As a result, knowledge graphs and related graph structures play a central role in intelligent education \citep{peng2023knowledge}. Thus, generating exam papers based on knowledge graph aligns better with real-world teaching practices, being a more natural choice \citep{tomasevic2020overview}.

	\begin{figure*}[pos=t]
		\centering
		\includegraphics[width=\linewidth]{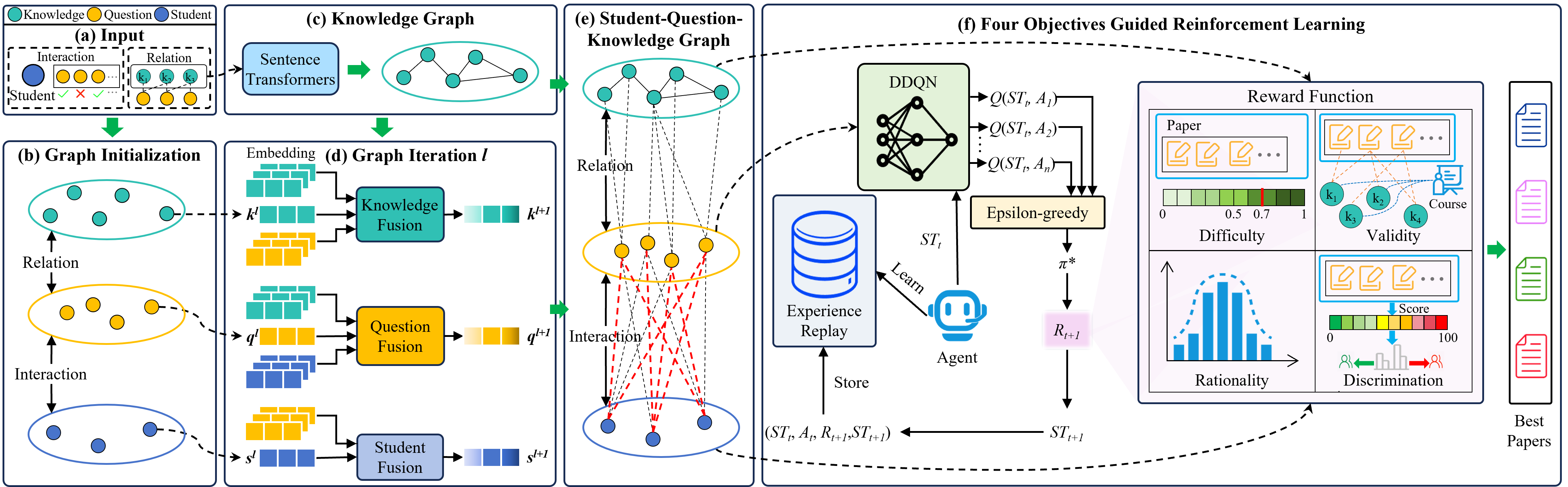}
		\caption{The overall overview of GRL-EPG: (a) The model input: knowledge (green), question (yellow), and student (blue); (b) The initialization of student-question-knowledge graph based on learning records, question-knowledge relations, and knowledge relations; (c) Construction of knowledge graph via SentenceTransformers; (d) The embedding layer and fusion layer for iteration via hierarchical attention mechanism; (e) Student-question-knowledge three-layer heterogeneous graph via Graph Cognitive Diagnosis; (f) Reinforcement learning-based exam paper generation framework via multi-objective optimization: difficulty, validity, rationality, and discrimination.}
		\label{graph}
	\end{figure*}

\section{Problem Definition}\label{3}
Suppose there is a set of students participating in a course, a set of knowledge points covered by course content, and a set of questions in the learning system called a question bank, each of them examines one or multiple knowledge points. Each student has own learning records. The comprehensive specification of exam paper can be expressed as $\mathcal{M} = \{n, y, r_{1}, r_{2}, r_{3}, r_{4} \}$, where $n$ denotes the number of questions in the exam paper, $y$ represents the total score of the exam paper, $r_{1}$, $r_{2}$, $r_{3}$ and $r_{4}$ respectively denotes the four predefined attributes: difficulty, validity (knowledge coverage), rationality (students' score distribution), and discrimination (distinguish students with varying levels of proficiency). The question-knowledge matrix of the paper $\mathcal{M}$ is as follows:
\begin{equation}
	\label{exampaper}
	\centering
	\mathcal{M} = 
	\begin{bmatrix}
		q_1(k_{1}) & q_1(k_{2}) & \cdots & q_1(k_{C}) \\
		q_2(k_{1}) & q_2(k_{2}) & \cdots & q_2(k_{C}) \\
		\vdots & \vdots &  \ddots  & \vdots \\
		q_n(k_{1}) & q_n(k_{2}) & \cdots & q_n(k_{C}) \\
	\end{bmatrix},
\end{equation}
where each element is 0 or 1, if $c$-th knowledge is included in $j$-th question, the value of $q_{j}(k_{c}) = 1$, otherwise $q_{j}(k_{c}) = 0$.

In this field, the goal of EPG task is to select a given number $n$ of questions from question bank $\mathcal{Q}$, generating a exam paper with total score $y$ that meets four predefined attributes based on students' current learning records. The goal of PPG task is to efficiently generate multiple parallel exam papers that not only achieve similar predefined multi-objective optimization in assessment quality but also maintain hierarchical equivalence across four levels: individual student, students groups, question, and knowledge, where the questions should be not entirely identical.

\section{Methodology}\label{4}

In this section, we will present the each component of our proposed GRL-EPG framework with overall overview shown in Fig. \ref{graph}. The first component is the construction of student-question-knowledge heterogeneous graph, including: (1) the initialization graph consisting of student-question interactions based on learning records, question-knowledge relations from Equation. \ref{exampaper}, and knowledge relations based on automatic knowledge graph construction technology as shown in Fig. \ref{graph}.(c), (2) graph cognitive diagnosis consisting of embedding layer, fusion layer, and output layer, to jointly learn the relation representations of student-question-knowledge graph and infer students' performance on questions without answer records (red lines in Fig. \ref{graph}.(e)). The second component is a paper update framework based on the three-layer heterogeneous graph and four-objective guided reinforcement learning to generate optimal exam paper. The third component is a parallel paper generation algorithm based on the constructed graph. Notations and descriptions in our method are shown in Table. \ref{notation}.

\begin{table}[]
	\caption{The notations and descriptions in two components: construction of student-question-knowledge heterogeneous graph, and exam paper update framework.}
	\label{notation}
	\begin{tabular*}{\tblwidth}{@{}cl@{}}
		\toprule
		Notations & Descriptions                               \\
		\midrule
		$s$, $S$, $\mathcal{S}$  & Individual, trainable matrix, and set of students        \\
		$q$, $Q$, $\mathcal{Q}$  & question, trainable matrix, and set of questions         \\
		$k$, $K$, $\mathcal{K}$  & knowledge, trainable matrix, and set of knowledge          \\
		$\mathcal{G}$       & Graph                                                      \\
		$\mathcal{N}$        & Nodes set of Graph                                         \\
		$r$(), $\mathcal{R}$       & Relation, relation set of Graph                       \\
		$y$         & Score on exam paper                           \\
		$H$         & Vector representations of heterogeneous graph \\
		$rr$        & Response results                              \\
		$F$         & Score distribution of student sets on exam    \\
		\midrule
		$ST$       &State of exam paper                          \\
		$A$         & Actions of replacing a question in paper        \\
		$R_{t}$, $R$     & Reward value, reward function                \\
		$\pi^{*}$     & Policy: action selection                     \\
		$Q^{\pi}$   & State-action value function                              \\ 
		$\gamma$     & Discount Factor                               \\
		$T$        & Transition of exam paper                      \\
		$r_{1}$    & Difficulty of exam paper                   \\
		$r_{2}$    & Validity of exam paper                     \\
		$r_{3}$    & Rationality of exam paper                      \\
		$r_{4}$   & Discrimination of exam paper                    \\
		\bottomrule
	\end{tabular*}
\end{table}

\subsection{Student-Question-Knowledge Graph}\label{4.1}
The foundation of GRL-EPG is to construct the three-layer student-question-knowledge heterogeneous graph. This graph is divided into three parts: student-question interaction graph, question-knowledge relation graph, and knowledge graph. The followings are respective introductions of them.

\subsubsection{Student-Question Interaction Graph}\label{4.1.1}
This graph, consisting of students' learning response sequences from training data as illustrated in Fig. \ref{graph}.(a), can be expressed as $\mathcal{G}_{sq} = \{ \mathcal{S} \cup \mathcal{Q}: r_{(s, q)} \}$. If student $s_{i}$ has a record of answering question $q_{j}$, the interaction $r_{(s_{i}, q_{j})} = 1$. During the initialization of this graph as shown in Fig. \ref{graph}.(b), the response results (correct or not) are not included.

\subsubsection{Question-Knowledge Relation Graph}\label{4.1.2}
This graph, composed of the relations between questions and knowledge from training data as shown in Fig. \ref{graph}.(a), can be expressed as $\mathcal{G}_{qk} = \{ \mathcal{Q} \cup \mathcal{K}: r_{(q, k)}\}$. The initialization of this graph is constructed based on question bank $\mathcal{Q}$ and covered knowledge set $\mathcal{K}$ as shown in Fig. \ref{graph}.(b). If knowledge $k_{c}$ is examined in question $q_{j}$, relation $r_{(q_{j}, k_{c})} = 1$. $r_{(q, k)}$ is the set of all $r_{(q_{j}, k_{c})}$. Each question examines one or multiple knowledge.

\subsubsection{Knowledge Graph}\label{4.1.3}
This graph, consisting of knowledge set $\mathcal{K}$, relations between questions and knowledge $\mathcal{G}_{qk}$, and texts $\mathcal{T}$ from training data, can be express as $\mathcal{G}_{k} (\mathcal{K}, \mathcal{R}_{(\mathcal{G}_{qk}, \mathcal{T})})$. $\mathcal{K}$ constitutes each knowledge node in this graph $\mathcal{G}_{k}$. $\mathcal{R}_{(\mathcal{G}_{qk}, \mathcal{T})} = \{ r(k_{i}, k_{j}): 0, 1 \} $ denotes the set of relations between knowledge nodes. If knowledge $k_{i}$ and $k_{j}$ are considered to be related, $r(k_{i}, k_{j}) = 1$, the mastery on them will influence each other. In this paper, we use undirected graph, i.e bidirectional relations, to simplify the problem: there is $r(k_{j}, k_{i}) = 1$ if $r(k_{i}, k_{j}) = 1$.

However, most datasets lack explicit relations among knowledge points. Manual annotation by experts is time-consuming and prone to bias \citep{gao2021rcd}. Current exam paper generation methods have not effectively leveraged the potential of knowledge graphs. To address this, we extract and utilize existing information from publicly available datasets: (1) knowledge has not only numerical IDs but also their corresponding textual names, which explicitly describe the underlying concepts. For example, in the ASSISTments0910 dataset, knowledge points include meaningful labels such as \emph{Percents}, \emph{Proportion}, and \emph{Volume Sphere}. To compute similarity between knowledge, we obtain similarity relations; (2) the associations between knowledge and questions come directly from the knowledge-question annotations provided in the datasets, specifying which knowledge each question assesses. When two knowledge appear together in the annotation set of the same question, we treat them as having a collaboration relation.

Specifically, as shown in Fig. \ref{graph}.(c), we firstly employ the SentenceTransformer model \citep{choi2021evaluation} to get relations from the textual information of knowledge. SentenceTransformer is a pre-trained sentence embedding model based on BERT, which can generate embedding representations for input sentence texts and has shown to outperform on common related tasks \citep{su2023multi}. In our framework, we adopt it to generate semantic embeddings $E_{k_{i}}$ of knowledge $k_{i}$'s text, and use Cosine similarity to compute the semantic similarity between different knowledge embeddings. This process is the computation of similarity relation. On the other hand, if knowledge $k_{i}$ and $k_{j}$ are simultaneously examined in the same question $q$, there will be a collaboration relation between them.

Thus, we extract co-occurrence information $\mathcal{I}_{co}$ by identifying knowledge that appear together in the same question based on their association with questions. The union of these two factors determines relations between knowledge, resulting in the relation set of knowledge nodes $\mathcal{R}_{(\mathcal{G}_{qk}, \mathcal{T})}$, 
\begin{equation}
	\label{relation}
	r(k_{i}, k_{j}) = f_{r}(Cosine(E_{k_{i}}, E_{k_{j}}), \mathcal{I}_{co}(\mathcal{G}_{qk_{i}}, \mathcal{G}_{qk_{j}})),
\end{equation}
where $f_{r}$ is an indicator function. 

\subsubsection{Graph Cognitive Diagnosis} \label{4.1.4}
In this subsection, the graph cognitive diagnosis model based on RCD \citep{gao2021rcd} jointly learn the relation representations of students, questions, and knowledge as shown in Fig. \ref{graph}.(d), constructing the three-layer heterogeneous graph and inferring students' mastery levels on knowledge and responses results of questions without answer records which are red lines as shown in Fig. \ref{graph}.(e).

\textbf{Embedding Layer:} We first encode students, questions, and knowledge with d-dimension embedding matrix, i.e, $S \in \mathbb{R}^{N \times d}, Q \in \mathbb{R}^{M \times d}, K \in \mathbb{R}^{C \times d}$. Then, for each student $i$, question $j$, and knowledge $c$, we obtain their representation using one-hot vector, i.e, $x_{i} \in \{0, 1\}^{N}$, $x_{j} \in \{0, 1\}^{M}$, $x_{c}  \in \{0, 1 \}^{C} $. Then, embedding layer can be expressed as, 
\begin{equation}
	\label{embedding}
	s_{i}^{0} = x_{i}^{T}S,  \quad   q_{j}^{0} = x_{j}^{T}Q, \quad k_{c}^{0} = x_{c}^{T}K.
\end{equation}

\textbf{Fusion Layer:} The core goal of this layer is to unify the modeling of inter-layer interactions and intra-layer structures in the heterogeneous student-question-knowledge graph via iterative multi-layer fusion. Through this process, the embeddings of all three node types (students, questions, and knowledge) are progressively refined, providing accurate relational features for subsequent score prediction and exam paper generation.

The fusion mechanism proceeds in three node-specific sub-processes: Knowledge-node fusion. Each knowledge node integrates three sources of information: (1) its embedding from the previous iteration, (2) aggregated relational signals from neighboring knowledge nodes, and (3) aggregated signals from associated problems. Node-level attention weights quantify the contribution of each neighboring knowledge and problem node, while graph-level attention weights balance the relative contributions between knowledge and problem aggregations, yielding a refined embedding.

Problem-node fusion: each problem node likewise integrates (1) its previous embedding, (2) aggregated relational features from linked knowledge concepts, and (3) aggregated interaction features from engaged students. Similar to knowledge nodes, node-level and graph-level attention weights jointly regulate the importance of heterogeneous information sources during embedding refinement.

Student-node fusion. This process is slightly simpler: each student node integrates its previous embedding with aggregated interaction signals from solved problems. Only node-level attention is required here, because this subgraph involves a single student–problem interaction type. 

Across all three cases, the key mechanism is the multi-granularity attention design (node-level and graph-level), which dynamically balances signals of different types and different relational strengths, ensuring that the resulting node embeddings faithfully capture the rich structural dependencies and multi-type interactions embedded in the heterogeneous graph. More details of fusion layer are in supplementary materials.

\textbf{Output Layer:} After iterating to obtain the final fused embedding vectors $\mathcal{K}$, $\mathcal{Q}$, and $\mathcal{S}$, fully connected networks is used to integrate the knowledge embeddings into student and question embeddings respectively, refining graph structure and establishing the final three-layer heterogeneous graph of student-question-knowledge as illustrated in Fig. \ref{graph}. (e), i.e,
\begin{equation}
	\label{output1}
	H_{\mathcal{S}}^{(\mathcal{K})} = \sigma(f_{sk}(\mathcal{S} \oplus \mathcal{K})),
\end{equation}
\begin{equation}
	\label{output2}
	H_{\mathcal{Q}}^{(\mathcal{K})} = \sigma(f_{qk}(\mathcal{Q} \oplus \mathcal{K})),
\end{equation}
where $f_{sk}$, $f_{qk}$ denote the fully connected networks. From this relation-aware representation, the response result $ rr_{ij} $ of student $i$ on question $j$ can be inferred by 
\begin{equation}
	rr_{ij} = \frac{1}{|\mathcal{K}_{j}|}\sum_{k \in \mathcal{K}_{j}}\sigma(F(h_{i}^{(k)} - h_{j}^{(k)})),
\end{equation}
where $h_{i}^{(k)} \in H_{\mathcal{S}}^{(\mathcal{K})}$, $h_{j}^{(k)} \in H_{\mathcal{Q}}^{(\mathcal{K})}$, $F$ is the fully connected layers. The training loss function utilizes binary cross entropy:
\begin{equation}
	Loss = -\sum_{i} (u_{i} \log{rr_{ij}} + (1-u_{i})\log{(1-rr_{ij})}),
\end{equation}
where $u_{i}$ is the corresponding ground truth.

For the exam paper with $n$ questions, the predicted total score of the exam paper for student $i$ can be expressed as:
\begin{equation}
	\label{score}
	y_{i} = \sum_{j=1}^{n} rr_{ij} \cdot sc_{j},
\end{equation}
where $sc_{j}$ denotes the score of question $j$.

Finally, the exam score of student sets $\mathcal{S}$ is $ \{y_{1}, y_{2}, ..., y_{N} \}$, their overall score distribution on this exam paper as $F_{p}$.

\subsection{Exam Paper Update} \label{4.2}
In this part, we design a exam paper update framework based on the Rainbow reinforcement learning \citep{Hessel2018}, using a \textbf{D}ouble \textbf{D}eep \textbf{Q}-\textbf{N}etwork (DDQN) for parameter updates which consists of online network and target network. The former selects actions based on the current policy, and the latter computes target Q-values for stable reward estimation during training. Thus, the agent selects a sequence of actions across different states of the exam paper to optimize multiple predefined objectives. This process can be formalized as a \textbf{M}arkov \textbf{D}ecision \textbf{P}rocess (MDP) which is a tuple $< ST, A, R, \pi^{\ast}, \gamma, T>$, simulating and analyzing decision-making problems through the interaction of state $ST$, action $A$, rewards $R$ and so on.

\textbf{State $ST$:} $ST_{t} \in ST$ denotes the state of present exam paper at step $t$.

\textbf{Action $A$:} $A_{t} \in A$ denotes the action will be taken at step $t$ based on state $ST_{t}$. Here, action is defined as replacing a question in current exam paper with a non-repeating new question $q_{j}^{\prime}$ from the question bank based on the question drawing strategy.  

\textbf{Reward $R$:} the defined reward function, $R_{t} \in R$ denotes the reward value at step $t$. After selecting an action $A_{t}$, the agent will get the next reward $R_{t+1}$.

\textbf{Policy $\pi^{\ast}$:} action selection, which defines the state-action value function $Q^{\pi}(ST,A)$. This function denotes the probability distribution over actions for each state.

\textbf{Discount Factor $\gamma$:} $\gamma \in [0, 1]$, it determines the present value of future rewards, helping control the balance between short-term gains and long-term goals.

\textbf{Transition $T$:} After replacing $q_{j}$ with a new question $q_{j}^{\prime}$, the state of exam paper will update to $ST_{t+1}$ from $ST_{t}$.

The exam paper generation problem is formulated as a decision-making task within a reinforcement learning (RL) framework, where each question selection corresponds to an action taken by the agent in the environment. The update flow of exam paper is defined as follows: at step $t$, the agent acquires state of current exam paper and utilizes double deep Q-Network to calculate which question should be replaced based on state-action value function. Then, the agent selects a question from the question bank using $\epsilon$-greedy and multi-step learning strategy. Thus, exam paper is updated to state $ST_{t+1}$. After simulating students' performance on the updated exam paper, the agent obtain reward $R_{t+1}$, and this transition will be stored into the experience memory based on prioritized replay \citep{Hessel2018}, as illustrated in the Fig. \ref{graph}. (f). The detailed training procedure is structured as follows:
\begin{itemize}[label=\textendash]
	\item Network initialization. Initialize the experience replay buffer with a predefined capacity (memory size). Randomly initialize the parameters $\theta$ of online network and $\theta^-$ of target network.
	\item Exam paper initialization. Randomly selecting $n$ distinct questions from the question bank non-repetitively generates the initial state of the exam paper, and precompute the reward (aggregate attribute values).
	\item Optimal position selection. At each time step $t$, for every question in the paper, sequentially mask it and compute the reward of the remaining $n-1$ questions. Then, among the $n$ reward values, identify the position $j$ where masking the $j$-th question yields the maximum, and remove this question from current exam.
	\item Question selection. The agent follows the $\epsilon$-greedy policy to select substitute question, which is a classic method to balance the exploitation and exploration of reinforcement learning through parameter $\epsilon$ dynamically adjusting action selection, i.e., following $\pi^{\ast}(ST_{t})$ with $1-\epsilon$, otherwise randomly selection from $A$ with $\epsilon$.
	\item Update paper. Add the selected question $q_{j}^{\prime}$ to the exam paper, updating its state, then put $T$ into the experience replay buffer.
	\item Experience replay. The agent employs the experience replay mechanism to randomly sample a mini-batch of transitions from the experience replay buffer, which could mitigate temporal correlations in sequential data and enhances the stability of the learning algorithm by utilizing uncorrelated training samples.
	\item Update target $Q$ value $Q^{'}$.
	\item In the training process, stochastic gradient descent is used to minimize mean square error loss.
	\item Update network parameters. To stabilize Q-value estimation, we implement a delayed update mechanism for the Target Network, which synchronize the Target Network parameter $\theta^{-}$ with the Online Network parameter $\theta$ every $m$ steps.
\end{itemize}

More details can be found in supplementary materials.

\textbf{Multi-Objective Rewards.} Based on the expected goals of teachers when generating exam papers in practical teaching scenarios \citep{yuan2013statistical, wu2022examgan}, four specific objectives: difficulty, validity, rationality, and discrimination, are employed in this paper to form the reward function.

\begin{itemize}
	\item {{\bfseries Difficulty:}} This attribute should align with the level pre-specified by the teacher. However, since the actual difficulty of the exam paper cannot be obtained, we use the average performance of student groups on the exam paper as a substitute. Thus, $r_{1}$ denotes the distance between students' average score on exam $\overline{\mu}$ and desirable difficulty level $d$, $\hat{o}$ is the total score, 
	\begin{equation}
		\label{difficulty}
		r_{1} =  \frac{\hat{o} - |\overline{\mu} - d|}{\hat{o}}.
	\end{equation}
	
	\item {{\bfseries Validity:}} Knowledge coverage, the proportion of each knowledge examined in the exam paper $\mathcal{V}_{p}$ should align with the counterparts in this course $\mathcal{V}$ \citep{shang2023reinforcement}. Thus, $r_{2}$ measures the similarity between $\mathcal{V}_{p}$ and $\mathcal{V}$ using Cosine similarity, i.e,
	\begin{equation}
		\label{knowledgecoverage}
		r_{2} = Cosine(\mathcal{V}_{p}, \mathcal{V}) = \sum_{i = 1}^{C}\frac{v_{p_{i}} \cdot v_{i}}{||v_{p_{i}}||||v_{i}||},
	\end{equation}
	where $v_{p_{i}}$ denotes the proportion of $i$-th knowledge examined in the exam paper, i.e,
	\begin{equation}
		\label{knowledge}
		v_{p_{i}} = \frac{\sum_{j = 1}^{n}q_{j}(k_{i})}{\sum_{i = 1}^{C}\sum_{j = 1}^{n}q_{j}(k_{i})},
	\end{equation}
	and $v_{i}$ denotes the proportion of $i$-th knowledge in the course, their occurrence in the whole question bank is used as a substitute. In experiments, knowledge coverage is computed under entire question bank to ensure consistent model training and fair algorithmic comparison. In practical instructional scenarios, teachers can restrict input pool to questions associated with specific chapters, topics, or courses. Under such topic-filtered question bank, it naturally generates exam papers that align with actual teaching intentions and curriculum goals.
	
	\item {{\bfseries Rationality:}} The overall students' performance $F_{p}$ should approximate the distribution $F$ pre-specified by teachers. Thus, $r_{3}$ denotes the distance between $F_{p}$ and $F$ using $Wasserstein$ distance function \citep{shang2023reinforcement}, i.e,
	\begin{equation}
		\label{distribution}
		\begin{aligned}
			r_{3} &= Wasserstein(F_{p}, F) \\
			&= 1 - \mathop{inf}\limits _{\gamma \sim \prod{(F_{p}, F)} } E_{(x, y) \sim \gamma} [ ||x-y|| ],
		\end{aligned}
	\end{equation}
	where $\gamma \sim \prod{(F_{p}, F)}$ denotes the set of joint distribution $\gamma(x, y)$ whose marginals are respectively $F_{p}$ and $F$ \citep{shang2023reinforcement}. 
	
	\item {{\bfseries Discrimination:}} This attribute refers to the ability of the exam paper to distinguish between students with varying levels of proficiency \citep{yuan2013statistical, wu2022examgan}, i.e,
	\begin{equation}
		\label{discrimination}
		r_{4} = \frac{P_{T} - P_{B}}{\hat{o}},
	\end{equation}
	where $P_{T}$ represents the average score of the top 27\% of students and $P_{B}$ represents the average score of the bottom 27\%, based on their performance on exam paper.
	
\end{itemize}

Finally, we design a reward function to simultaneously optimize four objectives in exam paper, defined as:
\begin{equation}
	\label{reward}
	R = r_{1} + r_{2} + r_{3} + r_{4}.
\end{equation}
From a measurement perspective, the four reward components can be viewed as operationalized proxies of well-established assessment constructs. The difficulty reward approximates test-level difficulty and targeting, commonly used in CTT and IRT-based test assembly. The discrimination reward, computed via performance differences between high- and low-performing groups, is conceptually aligned with classical discrimination indices such as the point-biserial correlation. The validity reward reflects content validity by measuring the alignment between the generated paper’s knowledge distribution and the predefined curriculum structure. The rationality reward enforces score distribution targeting, which is conceptually related to maximizing test information around an instructor-specified ability range. This interpretation connects the reward design to classical educational measurement principles while retaining computational tractability \citep{lord2008statistical, shang2023reinforcement, kubiszyn2024educational}.

\begin{figure}[pos=t]
	\centering
	\includegraphics[width=\linewidth]{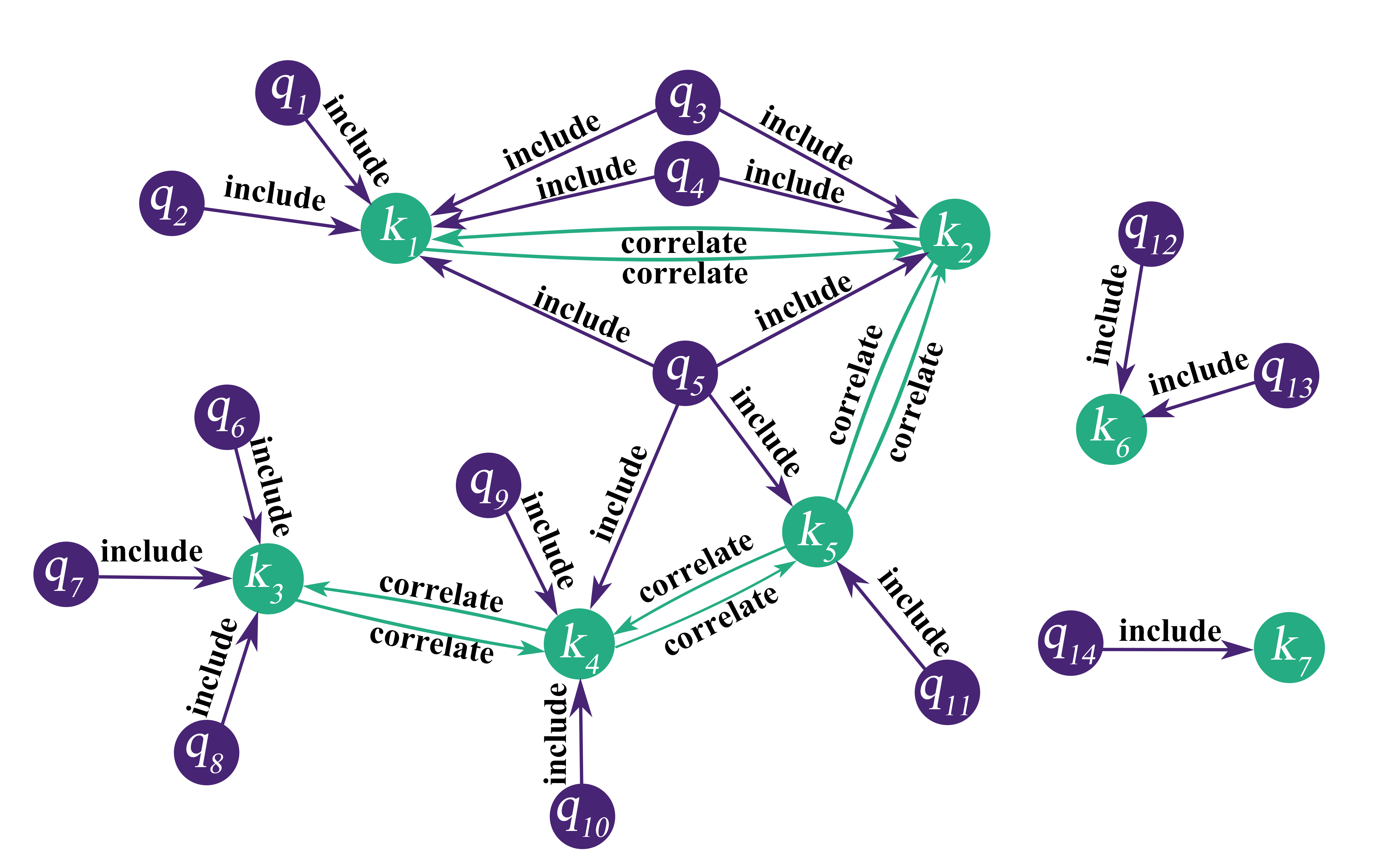}
	\caption{Toy examples of sub question bank included in each knowledge point (node) colored in green. Green lines connecting two knowledge points indicate a correlation between them. Purple nodes is the questions in sub question bank with purple lines linking them to each knowledge they examine. }
	\label{questionknowledge}
\end{figure}

\subsection{Parallel Paper Generation Algorithm}\label{4.3}

The parallel paper refers to the design of multiple exam versions with almost identical attributes during a test. While the questions are not exactly the same, multiple examined objectives remain consistent, ensuring that no examinees gain an unfair advantage or disadvantage based on the paper selected. Parallel papers are commonly used in large-scale assessments to prevent cheating and ensure fairness, while maintaining equivalence of exam scores \citep{wu2022examgan, shang2023reinforcement}.

Unlike previous methods that manually divided the sub-question space using clustering algorithm to generate parallel exam papers \citep{shang2023reinforcement}, our method leverages the student-question-knowledge heterogeneous graph constructed before, which already encompasses a natural sub question bank, i.e, the question sets linked to each knowledge node with its adjacent nodes, as illustrated in the Fig. \ref{questionknowledge}. Green nodes represent different knowledge points defined in the course, with the green lines connecting two knowledge points indicating a correlation between them. This pair of knowledge are considered adjacent ones, such as knowledge $k_{1}$ and $k_{2}$ connecting with each other. Some knowledge points are not connected to any other knowledge and are considered isolated, like knowledge $k_{6}$ and $k_{7}$. Furthermore, purple nodes denote different questions in the question bank $\mathcal{Q}$ with purple lines linking them to each knowledge they examine. Among them, some questions assess only a single knowledge point, such as questions $q_{1}$ and $q_{2}$ examining knowledge $k_{1}$, while others connect to multiple knowledge points simultaneously, such as question $q_{3}$ and $q_{4}$ both connecting with knowledge $k_{1}$ and $k_{2}$, with up to nine knowledge points being examined (among all datasets used in this study), as seen in question $q_{5}$ connecting with knowledge $k_{1}$, $k_{2}$, $k_{4}$, and $k_{5}$. 

We use this natural sub question bank as the action space in reinforcement learning framework for question substitution, constrained by the four previous indicators and reliability to evaluate equivalence between papers. In fact, to maximize multi-objective equivalence, selecting substitute questions from the same knowledge point or adjacent ones is a natural choice \citep{tomasevic2020overview}. Specifically, once a question $q_{j}$ is selected for replacement, the algorithm first searches the set of questions linked to the target knowledge examined in $q_{j}$ and randomly selects a substitute question from this set, followed by equivalence evaluation. If no suitable questions are found, the search expands to the adjacent knowledge' s question sets to broaden the candidate action space. For example, as shown in Fig. \ref{questionknowledge}, if no alternative questions are found under knowledge node $k_{2}$ that maintain multi-objective equivalence, the candidate action space will expand to include the sub-question sets of knowledge nodes $k_{1}$ and $k_{5}$, which are adjacent to $k_{2}$. If there are still no suitable questions, this question will be remained, not be replaced. For isolated knowledge node $k_{7}$, its question set contains only one question $q_{14}$. Thus, if this question is selected in a exam paper, the parallel paper will not replace it to maintain the maximum equivalence on the dimension of knowledge coverage. The specific process of our parallel paper generation method is shown in Algorithm \ref{parallel}.

\begin{algorithm}[!h]
	\caption{Parallel Paper Generation}
	\label{parallel}
	\KwIn{Exam paper $E$, knowledge graph $\mathcal{G}_{k}$, question-knowledge relation graph $\mathcal{G}_{qk}$}
	\KwOut{Parallel paper of $E$}
	n $\gets$ total number of questions in $E$, $q_{j}$ $\gets$ $j$-th question in $E$ \\
	\For{j in n}{ 
		$\mathcal{K}_{j}$ $\gets$ knowledge set relating with $q_{j}$ from $\mathcal{G}_{qk}$ \\
		$Q_{\mathcal{K}_{j}}^{(i)}$ $\gets$ question set relating with $i$-th knowledge in $\mathcal{K}_{j}$ \\
		$\mathcal{G}_{qk}(\mathcal{K}_{j})$ = $ \{$ $Q_{\mathcal{K}_{j}}^{(1)}$, $Q_{\mathcal{K}_{j}}^{(2)}$, ..., $Q_{\mathcal{K}_{j}}^{(|\mathcal{K}_{j}|)}$ $\} $            \\
		$\mathcal{Q} \gets \bigcap_{i=1}^{|\mathcal{K}_{j}|} (Q_{\mathcal{K}_{j}}^{(i)})$,  $\mathcal{Q}^{\prime} \gets \bigcup_{i=1}^{|\mathcal{K}_{j}|} (Q_{\mathcal{K}_{j}}^{(i)})$   \\
		$\mathcal{K}_{j}^{\prime}$ $\gets$ knowledge set relating with $\mathcal{K}_{j}$ from $\mathcal{G}_{k}$ \\
		$\mathcal{Q}^{\prime \prime} \gets \bigcup_{i=1}^{|\mathcal{K}_{j}|} (Q_{\mathcal{K}_{j}^{\prime}}^{(i)})$    \\
		$\phi_{\mathcal{Q}} = \{ q \in \mathcal{Q}, q \notin E  \}$   \\
		\eIf{ $|\phi_{\mathcal{Q}}| \textgreater 0$}{
			$q_{j}^{\prime} \gets $ select ($\phi_{\mathcal{Q}}$): randomly select question from $\phi_{\mathcal{Q}}$ \\
		}{
			\eIf{$|\phi_{\mathcal{Q}^{\prime}}| \textgreater 0$}{
				$q_{j}^{\prime} \gets $ select ($\phi_{\mathcal{Q}^{\prime}}$)
			}{
				\eIf{$|\phi_{\mathcal{Q}^{\prime \prime}}| \textgreater 0$}{$q_{j}^{\prime} \gets $ select ($\phi_{\mathcal{Q}^{\prime \prime}}$)
				}{
					$q_{j}^{\prime} \gets NULL$ \\
				}
			}
		}
		\If{$q_{j}^{\prime}$ not $NULL$} {
			$q_{j} \gets q_{j}^{\prime}$, replace $q_{j}$ with $q_{j}^{\prime}$
		}
	}
\end{algorithm}

\section{Experiments}\label{5}

\subsection{Datasets}\label{5.1}
We used three real-world datasets, ASSISTments0910, Statics2011, Junyi, which are all widely-used educational datasets, to evaluate the effectiveness of GRL-EPG. 
\begin{itemize}
	\item {{\bfseries ASSISTments0910:}} a benchmark educational dataset for student modeling from ASSISTments online learning platform for middle school mathematics \citep{shen2024survey}.
	\item {{\bfseries Statics2011:}} an engineering statics course from Carnegie Mellon University learning platform \citep{shen2024survey}.
	\item {{\bfseries Junyi:}} a mathematics dataset derived from Junyi platform, covering primary to high school \citep{shen2024survey}. 
\end{itemize}

\begin{table}[]
	\caption{The statistics of three datasets.}
	\label{dataset}
	\resizebox{\linewidth}{!}{
	\begin{tabular}{c|ccc}
		\toprule
		& ASSISTments0910 & Statics2011 & Junyi \\ 
		\midrule
		Students                      & 2627            & 317         & 5000  \\
		Questions                     & 15161           & 154         & 683  \\
		Knowledge            & 116             & 80          & 40    \\
		Response records              & 269663          & 105872       & 1049003 \\
		Response per students         & 102.65           & 333.98      & 209.8 \\
		Relations among knowledge      & 802             & 774         & 124   \\ 
		\bottomrule
	\end{tabular}
}
\end{table}

To ensure sufficient data for modeling each layer, we removed students with fewer than 15 responses, questions answered fewer than 3 times. Additionally, records missing student IDs, question IDs, or knowledge annotations were also excluded. Then, processed datasets was reordered, organized, and mapped to prepare for experiments. Our pre-processing procedures are similar to prior studies \citep{shang2023reinforcement, gao2021rcd}. Basic information of three datasets are shown in Table \ref{dataset}. The supplementary materials include detailed examples of relations and graph.

\subsection{Baselines}\label{5.2}
GRL-EPG model is compared with six representative baselines: two non-deep learning methods as representatives of random generation algorithms (RS \citep{chim2019automatic}) and meta-heuristic algorithms (MMGA \citep{nguyen2021multiple}), two hybrid methods integrating deep learning and meta-heuristic algorithms (PDP-EG, PGA-EG \citep{wu2020exam}), and two deep learning models (ExamGAN \citep{wu2022examgan} and MOEPG\citep{shang2023reinforcement}). Among the baselines, random generation and meta-heuristic algorithms represent classic rule-based and optimization-based automated methods widely used in educational assessment. The details of them are described as follows:

\begin{itemize}
	\item {{\bfseries RS\citep{chim2019automatic}:}} a representative of random generation algorithms using parametric randomization, and the best version are chosen to conduct comparison.
	\item {{\bfseries MMGA \citep{nguyen2021multiple}:}} a representative of meta-heuristic algorithms which has been selected as a classic baseline method \citep{shang2023reinforcement}, improves genetic algorithm by parallel migration strategies with Pareto optimums on multi objectives.
	\item {{\bfseries PDP-EG \citep{wu2020exam}:}} utilizes DKT model to trace students' mastery on knowledge, then adopts dynamic programming to optimize exam paper.
	\item {{\bfseries PGA-EG \citep{wu2020exam}:}} combines DKT model and improved genetic algorithm, transforming the problem of EPG into a chromosome coding sequence problem.
	\item {{\bfseries ExamGAN \citep{wu2022examgan}:}} applies DKT to model students' knowledge states, as input with question bank to a \textbf{g}enerative \textbf{a}dversarial \textbf{n}etworks (GAN) for multi-objective EPG.
	\item {{\bfseries MOEPG \citep{shang2023reinforcement}:}} uses DKT to track students' knowledge proficiency, then employs reinforcement learning to update exam paper. 
\end{itemize}

\subsection{Implementation Details} \label{5.3}
We implement all models in Python 3.8.0 with Pytorch 2.3.0, and conduct all experiments on a Linux server with Intel Core i7-12700 and RTX 4080 GPU devices. During the construction of multi-layer heterogeneous graph, we set learning rate to 0.0001, training epochs to 20, batch size to 128, and hidden layer size to 64. We used the gradient descent algorithm as the optimizer. Following previous work, we randomly select 50 students from each dataset to form a class for 100 times and evaluate their performance on the generated exam papers. Each paper consisted of 100 questions, with a uniform score of 1 point per question. We set question embedding size to 30, exam paper status dimension to $30 * 100$, hidden layer size to 128, batch size to 128, learning rate to 0.01, replay memory size to 2000, n step to 3, discount rate to 0.99, target update to 100, greedy parameter gradually decay from 1 to 0.01 in each train step with 0.001 decay rate. Our code, model details, and processed datasets are available at \url{https://github.com/Gzzz2022/GRL-EPG}.

\subsection{Evaluation Indicators} \label{5.4}
Four indicators with average are used to evaluate performance of GRL-EPG and the others on exam paper generation: 

\begin{itemize}
	\item {{\bfseries Difficulty:}} desirable difficulty level is that the average score of student groups locates around 70 \citep{yuan2013statistical, wu2020exam}. The value of difficulty closer to 1 indicates better alignment with the target difficulty level, which is set at 0.7.
	
	\item {{\bfseries Validity: }} higher validity indicates more closely aligns with required knowledge distribution \citep{shang2023reinforcement}.
	
	\item {{\bfseries Rationality: }} higher rationality indicates score distribution closer to ideal distribution  $F \sim N(70, 15^2)$ \citep{shang2023reinforcement}.
	
	\item {{\bfseries Discrimination: }} A higher discrimination level indicates better differentiation between students. Generally, a value greater than 0.39 is considered excellent \citep{yuan2013statistical, wu2022examgan}.
\end{itemize}

When evaluating PPG task, above four indicators assess quality at the overall group level. It also need to evaluate equivalence across parallel papers at individual, knowledge, and question levels with generation efficiency. To address this, we introduce reliability to assess individual-level equivalence. Furthermore, based on definition of parallel paper and constructed heterogeneous graph, we propose three novel metrics to evaluate equivalence at the knowledge and question levels. Finally, non-repetition and time taken to assess generation efficiency:

\begin{itemize}
	\item {{\bfseries Reliability:}} the consistency of obtained scores across different forms of the same exam should be maintained, i.e, when students take two parallel papers, their scores should be comparable. Cronbach's $\alpha$ coefficient is used to assess the consistency of student performance:
	\begin{equation}
		\label{reliability}
		\alpha = \frac{n}{n-1}(1-\frac{\sum_{i=1}^{n}\sigma_{y_{i}}^2}{\hat{\sigma}^2}),
	\end{equation}
	where $n$ is number of students, $\sigma_{y_{i}}^2$ refers to variance of all parallel papers of student $i$, $\hat{\sigma}^2$ denotes total variance. Higher reliability indicates better consistency.
	\item {{\bfseries Knowledge Distribution Entropy (KDE):}} The distribution of assessed knowledge across parallel papers is ideally expected to be uniform. Therefore, we propose Knowledge Distribution Entropy to evaluate the consistency of this distribution:
	\begin{equation}
		\label{kde}
		KDE = \sum_{i}\sum_{j} (-f_{k_{i}}^{(p_{j})}\log(f_{k_{i}}^{(p_{j})})),
	\end{equation}
	where $f_{k_{i}}^{(p_{j})}$ is proportion of knowledge $k_{i}$ in paper $p_{j}$.
	\item {{\bfseries Knowledge Frequency Quotient (KFQ):}} ideally, for knowledge $k_{i}$, parallel papers should contain same number of examined questions; therefore, total number $q_{k_{i}}$ should be divisible by number of parallel papers $n_{p}$. Therefore, we propose Knowledge Frequency Quotient to evaluate the consistency of assessment frequency across knowledge:
	\begin{equation}
		\label{kfq}
		KFQ = \sum_{k_{i}} min(q_{k_{i}}\bmod n_{p}, n_{p} - q_{k_{i}} \bmod n_{p}),
	\end{equation}
	where $\bmod$ computes the remainder.
	\item {{\bfseries Connected Components Entropy (CCE):}} there are some connected components in knowledge graph, each forming a locally independent subgraph of knowledge with internal relations and no external connections. Parallel papers should assess identical number of questions within each connected component. Thus, we propose Connected Component Entropy to evaluate this consistency:
	\begin{equation}
		\label{ce}
		CCE = \sum_{g_{i}\in\mathcal{G}_{cc}}\sum_{p_{i}\in\mathcal{P}} (-Q_{g_{i}}(p_{i})\log(Q_{g_{i}}(p_{i}))),
	\end{equation}
	where $\mathcal{G}_{cc}$ is the set of connected components in knowledge graph, $g_{i}$ is $i$-th one; $\mathcal{P}$ is the set of parallel papers, $p_{i}$ is $i$-th one; $Q_{g_{i}}(p_{i})$ is the proportion of questions related to $g_{i}$, which are examined in $p_{i}$.
\end{itemize}

These metrics are normalized, with higher values indicating a closer alignment with the ideal condition. Please note that, only two existing studies took considerations into the PPG task: ExamGAN \citep{wu2022examgan} and MOEPG \citep{shang2023reinforcement}. Thus, comparative experiments are only conducted among them and GRL-EPG.

	\begin{table*}[!ht]
	\centering
	\caption{Experimental results of four evaluation indicators with average of all methods on three datasets. Bold represents the best performance, while the underline represents the performance of the best baseline model. ``--'' indicates the method is inapplicable for certain indicator on that dataset.}
	\label{result}
	\begin{tabular*}{\textwidth}{@{} cl @{\extracolsep{\fill}} ccccccl @{}}
		\toprule
		Dataset & Evaluation & \multicolumn{1}{c}{RS} & \multicolumn{1}{c}{MMGA} & \multicolumn{1}{c}{PDP-EG} & \multicolumn{1}{c}{PGA-EG} & \multicolumn{1}{c}{ExamGAN} & \multicolumn{1}{c}{MOEPG} & \multicolumn{1}{c}{\textbf{GRL-EPG}} \\ 
		\midrule
		\multirow{5}{*}{ASSISTments0910} & Difficulty & 67.32\scriptsize$\pm$2.76 & 70.00\scriptsize$\pm$0.06 & 91.92\scriptsize$\pm$2.00 & 70.16\scriptsize$\pm$9.62 & 88.13\scriptsize$\pm$2.15 & \underline{92.23}\scriptsize$\pm$2.19 & \bfseries{96.25\scriptsize$\pm$0.15}* \\
		& Validity & 83.25\scriptsize$\pm$2.83 & 83.52\scriptsize$\pm$2.84 & 83.55\scriptsize$\pm$2.83 & \underline{92.22}\scriptsize$\pm$3.13 & 80.29\scriptsize$\pm$0.88 & 91.63\scriptsize$\pm$1.00 & \bfseries{98.20\scriptsize$\pm$0.10}* \\
		& Rationality & -- & -- & \textbf{\underline{93.49}\scriptsize$\pm$1.86} & 72.03\scriptsize$\pm$9.61 & 89.91\scriptsize$\pm$2.08 & 93.40\scriptsize$\pm$2.10 & 91.64\scriptsize$\pm$0.12 \\
		& Discrimination & -- & -- & 33.97\scriptsize$\pm$3.20 & 31.04\scriptsize$\pm$4.62 & 35.74\scriptsize$\pm$4.06 & \underline{41.04}\scriptsize$\pm$3.90 & \bfseries{60.21\scriptsize$\pm$0.24}* \\
		& Average & -- & -- & 75.73\scriptsize$\pm$1.41 & 66.36\scriptsize$\pm$5.09 & 73.52\scriptsize$\pm$1.29 & \underline{79.58}\scriptsize$\pm$1.10 & \bfseries{86.57\scriptsize$\pm$0.04}* \\ 
		\midrule
		\multirow{5}{*}{Statics2011} & Difficulty & 75.70\scriptsize$\pm$0.90 & 70.26\scriptsize$\pm$0.69 & 84.07\scriptsize$\pm$2.00 & 48.49\scriptsize$\pm$4.03 & 90.91\scriptsize$\pm$1.20 & \underline{99.56}\scriptsize$\pm$0.41 & \textbf{99.61\scriptsize$\pm$0.09} \\
		& Validity & 96.41\scriptsize$\pm$0.99 & 93.51\scriptsize$\pm$1.80 & 92.15\scriptsize$\pm$2.45 & \underline{98.06}\scriptsize$\pm$0.50 & 96.25\scriptsize$\pm$0.10 & 82.33\scriptsize$\pm$0.75 & \bfseries{99.26\scriptsize$\pm$0.08}* \\
		& Rationality & -- & -- & 85.39\scriptsize$\pm$1.92 & 50.38\scriptsize$\pm$4.03 & \underline{91.72}\scriptsize$\pm$1.11 & 89.76\scriptsize$\pm$0.54 & \bfseries{93.70\scriptsize$\pm$0.05}* \\
		& Discrimination & -- & -- & \textbf{\underline{24.39}\scriptsize$\pm$2.48} & 11.90\scriptsize$\pm$3.01 & 23.86\scriptsize$\pm$2.23 & 6.12\scriptsize$\pm$2.18 & 18.19\scriptsize$\pm$0.11 \\
		& Average & -- & -- & 71.50\scriptsize$\pm$1.16 & 52.21\scriptsize$\pm$2.58 & \underline{75.69}\scriptsize$\pm$0.95 & 69.44\scriptsize$\pm$0.53 & \bfseries{77.69\scriptsize$\pm$0.05}* \\ 
		\midrule
		\multirow{5}{*}{Junyi} & Difficulty & 66.91\scriptsize$\pm$2.40 & 70.01\scriptsize$\pm$0.08 & 93.22\scriptsize$\pm$1.33 & 72.60\scriptsize$\pm$0.09 & 85.87\scriptsize$\pm$1.07 & \underline{95.14}\scriptsize$\pm$0.69 & \bfseries{98.82\scriptsize$\pm$0.15}* \\
		& Validity & 90.54\scriptsize$\pm$1.82 & 90.42\scriptsize$\pm$2.18 & 93.13\scriptsize$\pm$2.36 & 95.78\scriptsize$\pm$0.17 & 84.36\scriptsize$\pm$0.57 & \underline{95.81}\scriptsize$\pm$0.80 & \bfseries{99.47\scriptsize$\pm$0.04}* \\
		& Rationality & -- & -- & \underline{93.61}\scriptsize$\pm$0.89 & 74.34\scriptsize$\pm$0.09 & 87.08\scriptsize$\pm$1.01 & 93.60\scriptsize$\pm$0.69 & \bfseries{97.07\scriptsize$\pm$0.06}* \\
		& Discrimination & -- & -- & \underline{22.95}\scriptsize$\pm$2.00 & 20.22\scriptsize$\pm$0.36 & 20.27\scriptsize$\pm$1.94 & 20.28\scriptsize$\pm$2.24 & \bfseries{39.56\scriptsize$\pm$0.13}* \\
		& Average & -- & -- & 75.73\scriptsize$\pm$0.85 & 65.74\scriptsize$\pm$0.05 & 69.40\scriptsize$\pm$0.71 & \underline{76.21}\scriptsize$\pm$0.67 & \bfseries{83.73\scriptsize$\pm$0.02}* \\ 
		\bottomrule
		\multicolumn{9}{l}{* indicates statistical significance over the best baseline, measured by t-test with $p$-value $\leq$ 0.01.}
	\end{tabular*}
\end{table*}

\subsection{Results} \label{5.5}

\subsubsection{Overall Performance Comparison} \label{5.5.1}
For RQ1, Table \ref{result} showed the experimental results of the proposed GRL-EPG on four evaluation indicators of exam paper compared with baselines. The ``Average'' row demonstrated that our proposed GRL-EPG framework significantly outperformed all baseline models under the average optimization of the four indicators. Regarding individual indicator, GRL-EPG achieved the best performance in most cases with significant differences (except discrimination on Statics2011, which is without significance), indicating that GRL-EPG offered a comprehensive optimization approach with robust domain-targeted performance guarantees. Furthermore, the fluctuations of results on all indicators were the lowest, suggesting most stable performance. These improvements stemmed from GRL-EPG's holistic modeling of the student-question-knowledge relations through the construction of three-layer heterogeneous graph, which fully leveraged both inter-layer interactions and intra-layer structural information.

It was noted that GRL-EPG's performance on rationality in ASSISTments0910 and discrimination on Statics2011 were not the best. We conducted an in-depth analysis and visualized generated exam paper results, as presented in the supplementary materials. They indicate that non-optimal performance in rationality stems from GRL-EPG's strong discrimination ability, which more accurately distinguishes high- and low-performing students. This leads to a wider score distribution and, consequently, a lower similarity between the predicted and target distributions, causing some degradation in fitting quality. This finding suggests that GRL-EPG captures richer and more precise information. Additionally, on Statics2011, the non-optimal discrimination performance is mainly due to the small size of question bank (154 questions), which limits the range of viable selections aligned with discrimination optimization. Moreover, frequent repeated attempts on the same questions result in more homogeneous student modeling, making it harder to distinguish differences. Notably, while prior methods achieve optimal performance among all baseline models on at most three or two indicators within a single dataset, our GRL-EPG framework consistently attains state-of-the-art results across nearly all indicators on all three datasets. This remarkable performance underscores GRL-EPG's ability to holistically integrate student-question interactions, question-knowledge relations, and knowledge text semantics, while effectively coordinating the optimization of all four objectives (difficulty, validity, rationality, and discrimination).

\subsubsection{Ablation Studies}
For RQ2, to investigate whether GRL-EPG can effectively integrate and optimize four distinct and potentially conflicting objectives ($r_{1}$ difficulty, $r_{2}$ validity, $r_{3}$ rationality, and $r_{4}$ discrimination), and to analyze the impact of each optimization metric on overall performance, we conduct the comprehensive ablation studies of GRL-EPG. 

\begin{table*}[!ht]
	\centering
	\caption{Ablation studies of GRL-EPG and its variant methods. w$-r_{i}$ means that GRL-EPG only remain $r_{i}$ and remove others.}
	\label{result2}
	\begin{tabular*}{\linewidth}{@{\extracolsep{\fill}}ccccccc@{}}
		\toprule
        Dataset    & Model & Difficulty & Validity      & Rationality      & Discrimination & Average \\
        \midrule
        \multirow{5}{*}{ASSISTments0910} & w$-r_{1}$    & \textbf{99.93\scriptsize$\pm$0.03}            & 82.70\scriptsize$\pm$2.99          & 92.46\scriptsize$\pm$0.41          & 49.01\scriptsize$\pm$1.28    & 81.03\scriptsize$\pm$0.79     \\
        & w$-r_{2}$    & 93.50\scriptsize$\pm$1.81                      & \textbf{98.47\scriptsize$\pm$0.06} & 94.37\scriptsize$\pm$0.95          & 49.83\scriptsize$\pm$1.28    & 74.84\scriptsize$\pm$0.63      \\
        & w$-r_{3}$     & 97.34\scriptsize$\pm$0.08                     & 65.96\scriptsize$\pm$2.47          & \textbf{97.83\scriptsize$\pm$0.05} & 38.23\scriptsize$\pm$0.22     & 76.39\scriptsize$\pm$0.32     \\
        & w$-r_{4}$     & 83.64\scriptsize$\pm$0.34                     & 70.22\scriptsize$\pm$1.00          & 85.42\scriptsize$\pm$0.32          & \textbf{66.29\scriptsize$\pm$0.10} & 84.04\scriptsize$\pm$0.63 \\ 
        & GRL-EPG       & 96.25\scriptsize$\pm$0.15 &98.20\scriptsize$\pm$0.10   & 91.64\scriptsize$\pm$0.12 &60.21\scriptsize$\pm$0.24 & \textbf{86.57\scriptsize$\pm$0.04} \\
        \midrule
        \multirow{5}{*}{Statics2011}     & w$-r_{1}$     & \textbf{99.63\scriptsize$\pm$0.07}            & 95.68\scriptsize$\pm$0.77          & 93.67\scriptsize$\pm$0.04          & 18.16\scriptsize$\pm$0.12    & 76.76\scriptsize$\pm$0.21      \\
        & w$-r_{2}$    & 95.61\scriptsize$\pm$0.68                     & \textbf{99.49\scriptsize$\pm$0.07} & 91.56\scriptsize$\pm$0.40          & 15.89\scriptsize$\pm$0.33     & 76.69\scriptsize$\pm$0.18     \\
        & w$-r_{3}$     & 98.18\scriptsize$\pm$0.01                     & 93.66\scriptsize$\pm$0.68          & \textbf{94.60\scriptsize$\pm$0.00} & 20.31\scriptsize$\pm$0.01     & 75.94\scriptsize$\pm$0.00    \\
        & w$-r_{4}$    & 95.21\scriptsize$\pm$0.00                     & 93.50\scriptsize$\pm$0.00          & 94.01\scriptsize$\pm$0.00          & \textbf{21.06\scriptsize$\pm$0.00} & 75.64\scriptsize$\pm$0.35 \\ 
        & GRL-EPG       & 99.61\scriptsize$\pm$0.09 &99.26\scriptsize$\pm$0.08   & 93.70\scriptsize$\pm$0.05 &18.19\scriptsize$\pm$0.11 & \textbf{77.69\scriptsize$\pm$0.05} \\
        \midrule
        \multirow{5}{*}{Junyi}           & w$-r_{1}$     & \textbf{99.98\scriptsize$\pm$0.01}            & 89.08\scriptsize$\pm$2.18          & 96.83\scriptsize$\pm$0.07          & 35.33\scriptsize$\pm$0.58     & 80.30\scriptsize$\pm$0.59     \\
        & w$-r_{2}$     & 88.35\scriptsize$\pm$1.40                     & \textbf{99.58\scriptsize$\pm$0.00} & 90.24\scriptsize$\pm$1.40          & 36.93\scriptsize$\pm$0.88     & 75.27\scriptsize$\pm$0.54      \\
        & w$-r_{3}$    & 98.14\scriptsize$\pm$0.05                     & 69.90\scriptsize$\pm$2.20          & \textbf{98.27\scriptsize$\pm$0.01} & 34.77\scriptsize$\pm$0.19     & 68.55\scriptsize$\pm$0.25     \\
        & w$-r_{4}$     & 79.05\scriptsize$\pm$0.28                     & 64.91\scriptsize$\pm$0.82          & 80.94\scriptsize$\pm$0.28          & \textbf{49.31\scriptsize$\pm$0.11} & 78.77\scriptsize$\pm$0.73 \\ 
        & GRL-EPG       & 98.82\scriptsize$\pm$0.15 &99.47\scriptsize$\pm$0.04   & 97.07\scriptsize$\pm$0.06 &39.56\scriptsize$\pm$0.13 & \textbf{83.73\scriptsize$\pm$0.02} \\
		\bottomrule
	\end{tabular*}
\end{table*}

Table \ref{result2} details the experimental results of all variants. As evident from diagonal entries which are all optimal performance for individual objectives or the average, GRL-EPG's ablated variants achieve superior performance on their respective isolated objectives but underperform on others. In contrast, the full GRL-EPG framework, while not attaining peak performance on any single objective, achieves the best overall balance across all four objectives (average). This trend holds consistently across all three datasets, these four distinct objectives are beneficial for exam paper generation. Therefore, the GRL-EPG method effectively considers all four objectives simultaneously to find the optimal paper, strongly demonstrating GRL-EPG's capability to effectively harmonize divergent objectives with potential conflicts and addressing the critical challenge in multi-objective optimization for automated exam paper generation. 

Experimental results across three datasets reveal that when models prioritize optimizing the discrimination of papers (denoted as w$-r_{4}$), performance on other objectives significantly deteriorates, indicating substantial conflicts between discrimination and other objectives. This phenomenon arises probably because high discrimination often necessitates including numerous challenging questions concentrated on complex or niche knowledge points. Consequently, many students may fail to get high scores and underperform, where a bimodal or long-tailed score distribution emerges (rationality), excessively difficult questions cause the overall exam difficulty to deviate from expected levels, and knowledge coverage (validity) drifts away from core curricular requirements. In fact, overly simplistic papers bring high average scores, reducing score variability and flattening discrimination, and excessively difficult papers bring low average scores, compressing variability and undermining discrimination. This underscores necessity of balancing difficulty and discrimination with respect to student ability distributions, question bank, and knowledge graph, a strength of our GRL-EPG's multi-objective comprehensive framework. 

Additionally, we observe that when the model prioritizes optimizing validity (w$-r_{2}$), performance on rationality ($r_{3}$) does not decline much compared to other models. Conversely, when the model focused on optimizing rationality (w$-r_{3}$), validity ($r_{2}$) exhibits a significant decline compared to others. This phenomenon can be attributed to the following mechanisms: the high knowledge coverage (validity) ensures that the exam paper comprehensively assesses students' mastery across diverse knowledge points, thereby students' varying proficiency levels across different topics naturally leading to a diverse score distribution, which is more likely to approximate the expected normal distribution. Contrarily, low knowledge coverage often results in papers that emphasize specific topics, students familiar with them achieve high scores, while those unfamiliar perform poorly, probably creating extreme score distributions: a bimodal or skewed distribution. On the other hand, models optimizing for rationality may prioritize question-level diversity (e.g., selecting those questions with diverse response results, not predominant correctness or incorrectness), rather than ensuring broad knowledge coverage. These findings underscore need for a balanced multi-objective approach to generate exam papers.

\subsubsection{Parallel Paper Performance}\label{5.5.2}

\begin{figure}[pos=t]
	\centering
	\includegraphics[width=\linewidth]{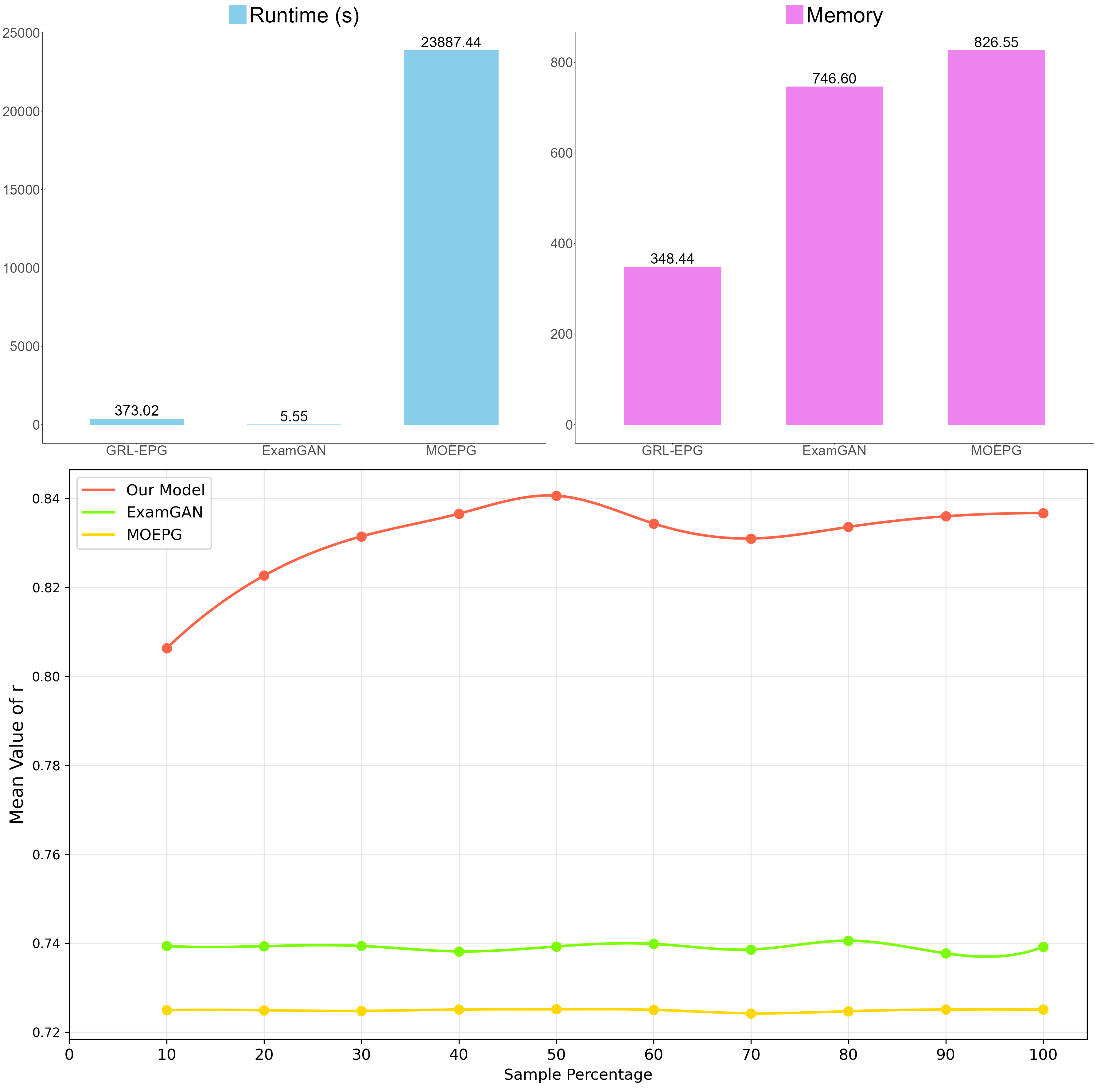}
	\caption{Comparisons of three models on runtime, memory, and sample efficiency.}
	\label{learningcurves2}
\end{figure}

\begin{figure*}[pos=t]
	\centering
	\includegraphics[width=\linewidth]{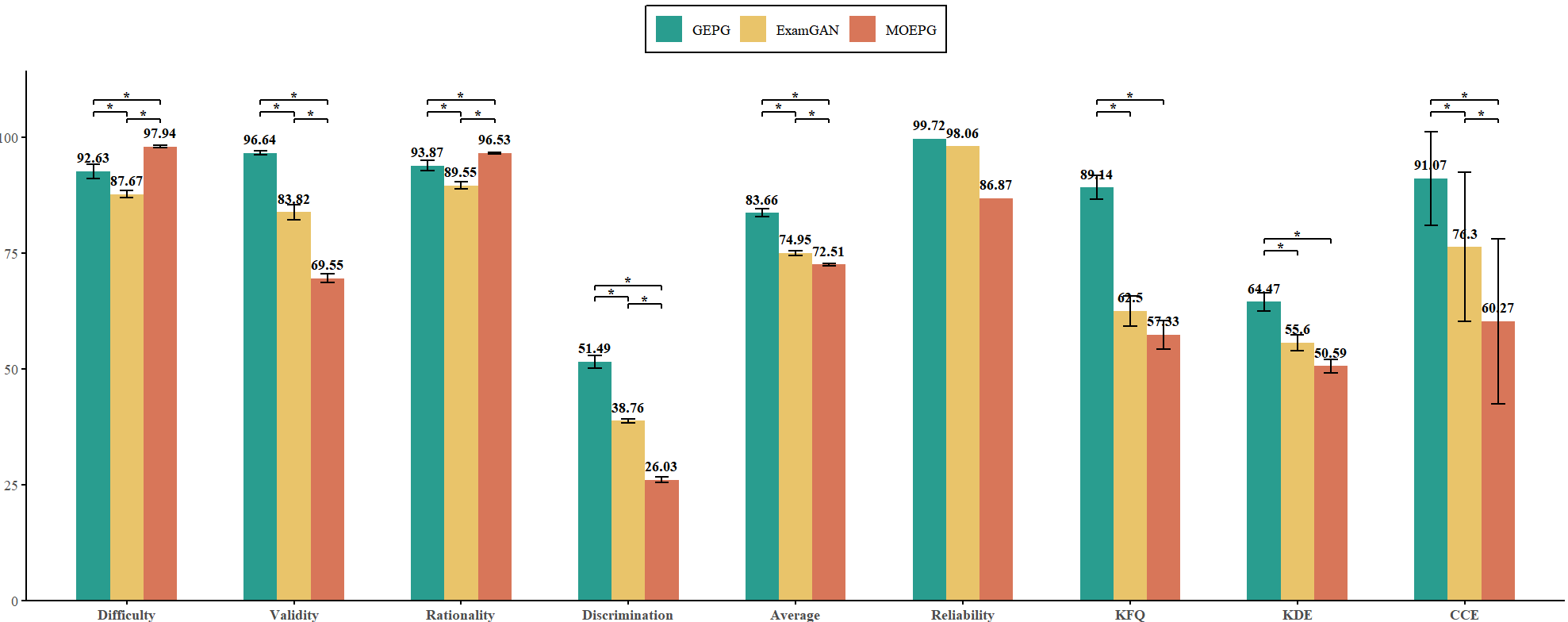}
	\caption{Experimental results of parallel paper generation. * indicates statistical significance, measured by t-test with $p$-value $\leq$ 0.01.}
	\label{parallelperformance}
\end{figure*}

For RQ3, only ExamGAN and MOEPG took PPG task into account, so we compared GRL-EPG with them. Given that the question banks of the Statics2011 and Junyi datasets were relatively small, we conducted experiments on ASSISTments0910 dataset to generate 20 parallel papers, maintaining consistent with prior research. The learning curves (Loss) of three models were illustrated in supplementary materials. Fig. \ref{learningcurves2} reports runtime, peak memory, and sample efficiency comparisons among three models. On runtime GRL-EPG requires 373.02s, which is two orders of magnitude faster than MOEPG (23887.44s) while not much slower than ExamGAN (5.55s). On memory GRL-EPG also has the smallest footprint (348.44) compared with ExamGAN (746.60) and MOEPG (826.55). The lower panel shows sample-efficiency (average of difficulty, validity, rationality, and discrimination) as training sample (question bank) percentage varies from 10\% to 100\%. GRL-EPG attains substantially higher performance at all sample rates, whereas ExamGAN and MOEPG remain near 0.749 and 0.725 respectively. This mild variation across sample percentage is likely because even a small subset of the question bank already provides sufficient coverage and redundancy of core knowledge and questions. Taken together, these results show that GRL-EPG provides the best overall balance for practical deployment: it preserves a small memory footprint, avoids the prohibitive runtimes observed in MOEPG, and critically delivers markedly higher and more sample-efficient exam-generation performance than both baselines. In particular, with only 10\% of training data GRL-EPG already outperforms the baselines, demonstrating substantially better sample efficiency and more stable gains as more data are added. The results on PPG task were shown in Fig. \ref{parallelperformance}.

\textbf{(a) Equivalence on the levels of overall student group and individual:} For the first four evaluation indicators with average, parallel papers generated by GRL-EPG demonstrated optimal overall performance. While there was a slight decrease in accuracy regarding difficulty and rationality, they still remained close to the best baseline. GRL-EPG significantly outperformed on validity and discrimination. The error bars, as long as overall distribution of papers in supplementary materials, all illustrated that parallel papers generated by each method showed minimal differences overall, maintaining consistency. The reliability results indicated that both GRL-EPG and ExamGAN exhibited nearly perfect internal consistency for each individual, reflecting strong equivalence.

Notably, while MOEPG performed best on difficulty and rationality from the two group-level indicators, it showed considerable weaknesses in reliability from the student-level indicator compared to GRL-EPG and ExamGAN. It means that when students face parallel papers generated by MOEPG, they may obtain significantly different scores, which actually violate the original intention of PPG task. For ExamGAN, it employed two generators \citep{wu2022examgan}, producing only one parallel paper at a time (i.e a single pair). When examining papers across different pairs, the repetition was extremely high due to mode collapse, which is a prevalent challenge in the practical deployment of GAN \citep{saxena2021generative} (with the lowest value at 94.17\%, making them nearly identical). This high repetition was a key factor enabling second high reliability (98.06\%) and the most rapid generation (100.14s).

\begin{figure*}[]
	\centering
	\includegraphics[width=\linewidth]{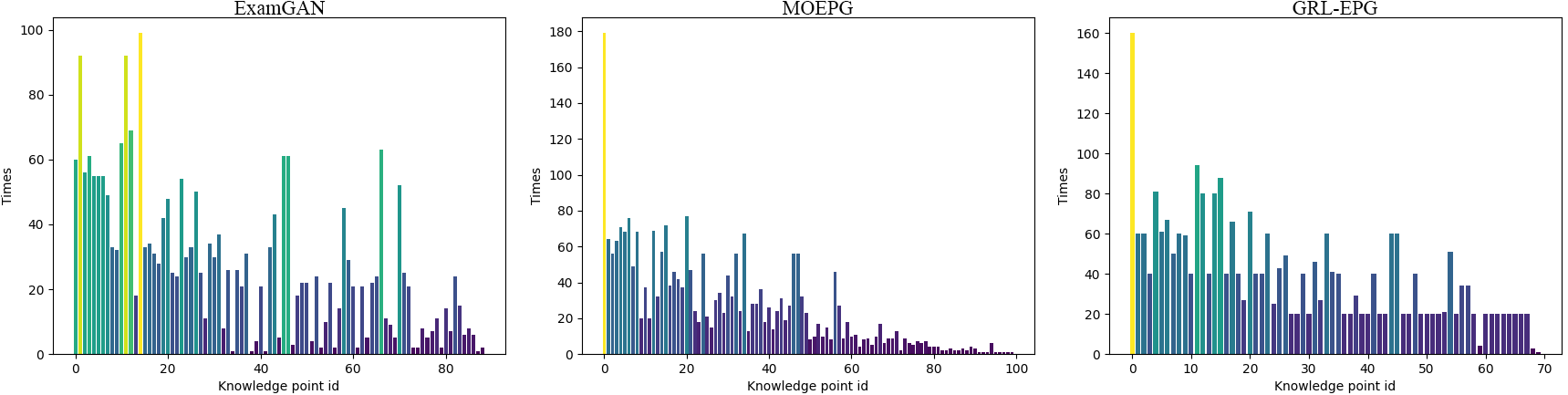}
	\caption{Total frequency of knowledge points examined across all parallel exam papers. The order of knowledge id were reordered from 0 facilitating presentation.}
	\label{parallelperformance3}
\end{figure*}

In conclusion, while MOEPG and ExamGAN demonstrate good performance in specific indicators (MOEPG excels in difficulty and rationality, whereas ExamGAN achieves highest time efficiency), both methods exhibit critical limitations that even contravene the foundational requirements of the PPG task. These inherent shortcomings starkly highlight GRL-EPG's superiority, as it uniquely harmonizes all four objectives while adhering to the core constraints of the PPG task, especially the equivalence of group and individual levels.

\textbf{(b) Equivalence on knowledge level:} The results of KDE and KFQ demonstrate superiority of GRL-EPG in maintaining equivalence on knowledge level. As illustrated in Fig. \ref{parallelperformance3}, in GRL-EPG, most knowledge frequencies are multiples of 20 (e.g., 20, 40, 60, 80, 160). Due to the presence of questions covering multiple knowledge, some frequency counts deviated from exact multiples of 20. Notably, the first knowledge showed extremely high frequency in GRL-EPG and MOEPG, likely reflecting its role as a core concept of the course. Meanwhile, ExamGAN and MOEPG examined a wider range of knowledge compared to GRL-EPG, but the examined frequencies exhibited greater fluctuations without clear patterns. Specifically, there were other three knowledge with exceptionally high frequencies in ExamGAN, diverging from focus on the first knowledge, suggesting a potential shift in examined emphasis of ExamGAN's generated papers. Additionally, MOEPG exhibited a severe long-tail distribution, indicating a dispersion in knowledge coverage across the generated papers and a lack of consistency. Thus, this highlighted clear advantage of GRL-EPG on the knowledge-level consistency and strong interpretability with clear correspondence between questions across different papers.

\begin{figure*}[]
	\centering
	\includegraphics[width=\linewidth]{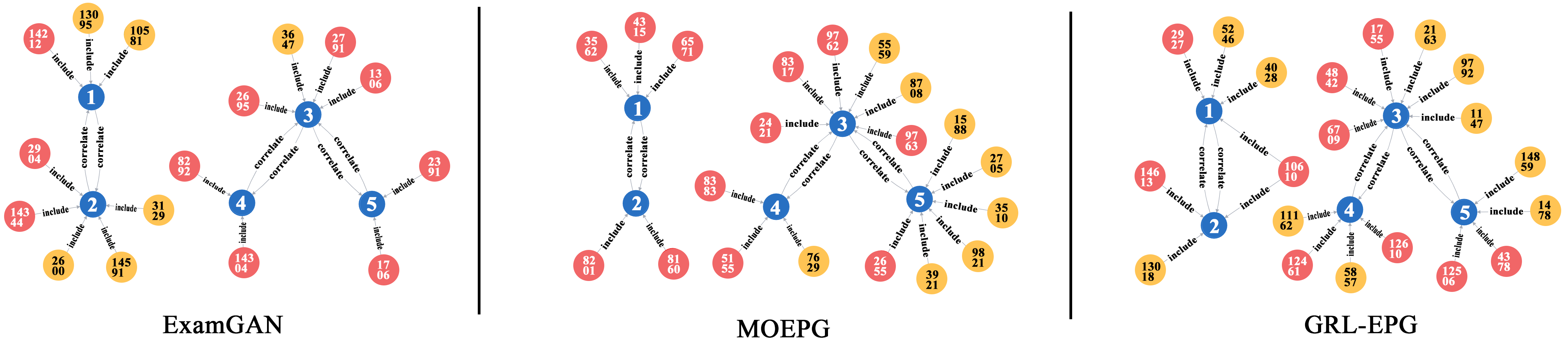}
	\caption{Toy examples of examined questions linking with five specific knowledge points colored blue across two parallel papers colored red and orange.}
	\label{parallelperformance4}
\end{figure*}

\textbf{(c) Equivalence on question level:} The CCE results show best consistency on examined questions. Fig. \ref{parallelperformance4} presents examples to illustrate differences among parallel papers. The orange nodes and red ones denote questions from two different parallel papers, and the blue nodes denote knowledge which are examined in all parallel papers generated by three methods. In GRL-EPG, the number of questions under each knowledge was nearly identical. For few cases where variations existed (such as knowledge 1 or 2), this was due to GRL-EPG expanding the question bank to related knowledge during parallel generation. Thus, within the connected component of knowledge 1 and 2, the number of examined questions remained consistent. In contrast, the other two methods exhibited uneven question distributions, with significant differences in the same connected component. This visualization highlighted GRL-EPG's superior performance in maintaining question-level equivalence across papers. Fig. \ref{parallelperformance3} and \ref{parallelperformance4} likely contributed to their significantly poorer performance in validity of Fig. \ref{parallelperformance}.

\subsection{Limitations} \label{5.6}
This study has some limitations. Firstly, based on the results of Statics2011 in Table \ref{result} and corresponding discussions, GRL-EPG may degenerate on the discrimination of exam paper based on small question bank due to the insufficient student-question-knowledge graph, which make students more likely to be homogeneous and impair the ability to distinguish different students. However, the overall performance of GRL-EPG is still outperforming. Addressing robustness under small item bank conditions, potentially through constraint relaxation or teacher-guided item selection, remains an important direction for future work.

Secondly, we just consider the response results of student-question interaction during the process of paper generation, ignoring the potential of situations caused by students' oversight or guessing. 

Thirdly, we just focus on four main attributes of exam paper in our methods, in the future studies we will deeply consider the others. 

Fourthly, the experimental evaluation is primarily conducted using historical response and behavior data, without direct involvement of teachers or students in live classroom settings. Consequently, the current results do not capture potential instructional factors in authentic educational environments. Future work will further examine practical usability and instructional effectiveness.

Finally, an inherent concern of automatically generated papers is the potential introduction or amplification of biases, which may affect educational fairness. Such biases can originate from the underlying question bank (e.g., uneven content coverage or historical performance disparities) or from optimization objectives that unintentionally favor certain learner profiles. In this study, GRL-EPG focuses on measurement-oriented criteria such as difficulty, discrimination, and content validity, but it does not explicitly model demographic or contextual fairness constraints. Therefore, the generated exam papers should be viewed as decision-support artifacts rather than fully autonomous assessment instruments. In practical use, human oversight, particularly by instructors, is essential to review, contextualize, and approve generated assessments. Incorporating fairness-aware constraints and ethical auditing mechanisms into automated test generation remains an important direction for future work.

\section{Conclusion} \label{6}
This paper proposed a general graph-based framework for parallel paper generation. Extensive experiments on multiple real-world datasets clearly demonstrated the superior performance, outperforming existing SOTA methods. It ensured parallel papers maintained equivalence across the levels of question, knowledge, individual, and group.

\section*{Supplementary Materials}
The mentioned supplementary tables and figures are included in the attachment to manuscript.

\printcredits
\bibliographystyle{cas-model2-names}

\bibliography{cas-refs}



\end{document}